\documentclass[10pt,letterpaper]{article}
\usepackage[letterpaper,hmargin=2.5cm,top=2.75cm,bottom=2.5cm,footskip=30pt]{geometry}
\usepackage[T1]{fontenc}
\usepackage{lmodern}
\usepackage{helvet}
\usepackage{amsmath,amssymb,graphicx,booktabs}
\usepackage[dvipsnames]{xcolor}
\usepackage{tikz}
\usepackage{titlesec,needspace}
\usepackage[shortlabels,inline]{enumitem}
\usepackage{caption}
\usepackage[numbers,sort&compress]{natbib}
\usepackage[hyphens]{url}

\definecolor{xhOrange}{HTML}{FF6B00}
\definecolor{xhBlue}{HTML}{0066FF}
\definecolor{paperheading}{HTML}{153967}
\definecolor{paperlink}{HTML}{16549D}
\definecolor{papernumber}{HTML}{AF4B0A}
\definecolor{abstractfill}{HTML}{F3F7FD}
\definecolor{abstractedge}{HTML}{ACC3E2}
\definecolor{paperdivider}{HTML}{7896BE}
\usepackage[colorlinks,allcolors=paperlink,breaklinks,bookmarksnumbered]{hyperref}
\newcommand{\papergradient}{%
  \hbox{\begin{tikzpicture}
    \shade[left color=xhOrange,right color=xhBlue] (0,0) rectangle (\linewidth,2.5pt);
  \end{tikzpicture}}%
}
\newcommand{\papertitle}{Democritus: Hierarchical Semantic Post-Training\texorpdfstring{\\}{ }for World-Action Models}
\title{\papertitle}
\IfFileExists{T1Montserrat-LF.fd}{%
  \newcommand{\authorfont}{\fontfamily{Montserrat-LF}\fontseries{b}\selectfont}
  \newcommand{\affiliationfont}{\fontfamily{Montserrat-LF}\fontseries{medium}\selectfont}
}{%
  \newcommand{\authorfont}{\sffamily\bfseries}
  \newcommand{\affiliationfont}{\sffamily\mdseries}
}
\newcommand{\paperauthorsep}{\texorpdfstring{\hspace{1.25em}}{, }}
\newcommand{\authormark}[1]{\texorpdfstring{%
  \raisebox{4.35pt}{\fontfamily{lmr}\fontseries{m}\fontsize{8}{8}\selectfont #1}}{}}
\newcommand{\affiliationmark}[1]{%
  \raisebox{3.6pt}{\fontfamily{lmr}\fontseries{m}\scriptsize #1}}
\newcommand{\correspondingmark}{%
  \tikz[baseline=0pt,x=1pt,y=1pt,line width=.48pt,line join=round]{%
    \draw[rounded corners=.55pt] (0,.2) rectangle (7.2,5);
    \draw (.15,4.75) -- (3.6,2.1) -- (7.05,4.75);
  }}
\newcommand{\paperauthors}{%
  Guoze Sun\authormark{1,2,*}\paperauthorsep Shilong Zou\authormark{1,*}\paperauthorsep
  Qinghua Xing\authormark{1,3}\paperauthorsep Zeyuan Ding\authormark{1}\paperauthorsep
  Yifan Sun\authormark{1}%
  \texorpdfstring{\\}{, }%
  Yong Dai\authormark{1}\paperauthorsep Jian Tang\authormark{1}\paperauthorsep
  Xiaozhu Ju\authormark{1,\,\correspondingmark}\paperauthorsep Hao Sun\authormark{2,\,\correspondingmark}}
\newcommand{\paperaffiliation}{%
  \affiliationmark{1}Beijing Innovation Center of Humanoid Robotics (X-Humanoid)\\[-1pt]
  \affiliationmark{2}Renmin University of China\qquad
  \affiliationmark{3}University of Science and Technology of China}
\newcommand{\paperauthornotes}{%
  \affiliationmark{*}\,Equal contribution.\qquad
  \affiliationmark{\correspondingmark}\,Co-corresponding authors.}
\newcommand{\paperbyline}{%
  {\authorfont\paperauthors}\\[4.5pt]
  {\normalsize\affiliationfont\paperaffiliation}\\[1pt]
  {\footnotesize\affiliationfont\paperauthornotes}}
\author{\paperbyline}
\date{}
\hypersetup{pdftitle={\papertitle},pdfauthor={\paperauthors}}
\usepackage[capitalize]{cleveref}
\newcommand{\curriculumref}{\cref{sec:curriculum}}

\setlist{topsep=2pt,itemsep=2pt,parsep=0pt}
\setlist[description]{leftmargin=2em}
\AddToHook{cmd/section/before}{\Needspace{7\baselineskip}}
\titleformat{\section}{\sffamily\bfseries\large\color{paperheading}}{\color{papernumber}\thesection}{.9em}{}
\titleformat{\subsection}{\sffamily\bfseries\fontsize{11}{13}\selectfont\color{paperheading}}{\thesubsection}{.9em}{}
\titleformat{\paragraph}[runin]{\sffamily\bfseries\small}{}{0pt}{}
\titlespacing*{\section}{0pt}{12pt plus 2pt minus 2pt}{6pt}
\titlespacing*{\subsection}{0pt}{9pt plus 2pt minus 1pt}{4pt}
\titlespacing*{\paragraph}{0pt}{2pt}{.7em}
\newcommand{\paperlogorule}{%
  \vbox to 2.5pt{%
    \vss
    \hbox to \linewidth{%
      \kern-3.2pt
      \raisebox{-4.5pt}[28pt][0pt]{\includegraphics[height=38pt]{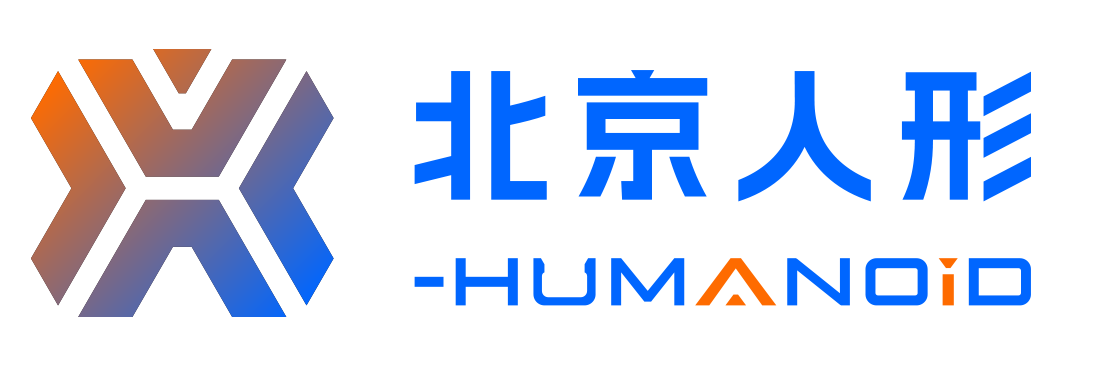}}%
      \kern-7pt\hfil
      \includegraphics[height=29.5pt]{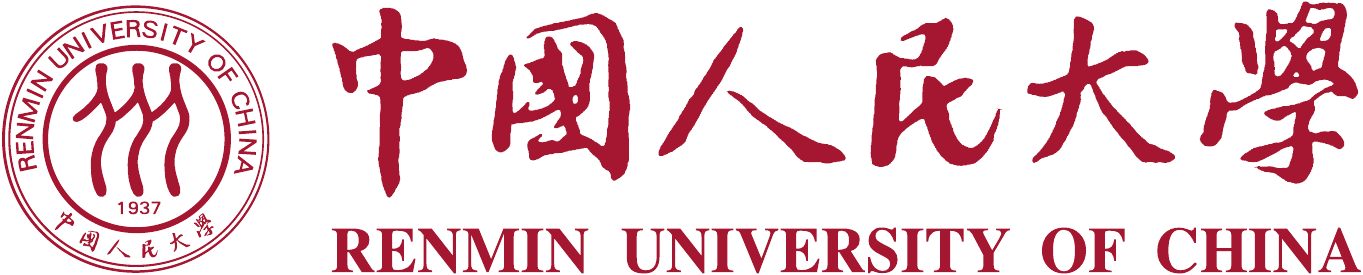}%
      \hfil
      \raisebox{-2.3pt}[30pt][0pt]{\includegraphics[height=34pt]{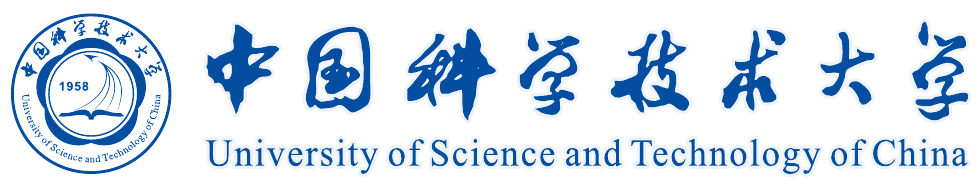}}%
      \kern-1.5pt
    }%
    \kern 7pt
    \nointerlineskip\papergradient%
  }%
}
\makeatletter
\renewcommand{\maketitle}{%
  \thispagestyle{plain}%
  \suppressfloats[t]%
  \par\begingroup
  \setlength{\parskip}{0pt}\centering\sffamily\bfseries
  \paperlogorule\nointerlineskip
  \vskip 12pt
  {\fontsize{17}{20}\selectfont\@title\par}
  \vskip 10pt
  {\color{paperdivider}\hrule height .55pt}
  \vskip 10pt
  {\fontsize{11.5}{14}\selectfont\@author\par}
  \endgroup
  \vskip 8pt
}
\makeatother

\newsavebox{\abstractbox}
\renewenvironment{abstract}{%
  \begin{lrbox}{\abstractbox}\begin{minipage}{\dimexpr\linewidth-40pt\relax}
    \setlength{\parindent}{0pt}%
    {\centering\sffamily\bfseries\large\color{paperheading}Abstract\par}
    \vspace{9pt}\normalfont\normalsize\ignorespaces
}{%
    \par
  \end{minipage}\end{lrbox}%
  \noindent\begin{tikzpicture}
    \node[rounded corners=6pt,line width=.4pt,draw=abstractedge,
          fill=abstractfill,inner xsep=19.8pt,inner ysep=15pt]
          {\usebox{\abstractbox}};
  \end{tikzpicture}\par
  \vspace{2pt}
}

\begin{document}
\maketitle
\begin{abstract}
Large-scale pretraining equips world-action models (WAMs) with rich priors over physical interactions. However, acquiring manipulation skills does not guarantee the ability to invoke and compose them through language. Providing fine-grained semantic supervision at pretraining scale, meanwhile, incurs substantial annotation costs. In this work, we introduce \textbf{Democritus}, a \emph{semantic post-training} framework that progressively aligns pretrained manipulation capabilities with language at different semantic granularities using only downstream demonstrations. Democritus enables fine-grained instruction following, compositional execution, and semantic termination without architectural modifications. Using the same pretrained checkpoint and robot demonstrations as OpenWAM, Democritus consistently improves performance across four evaluation settings, raising success rates from 48.7\% to 71.0\% on RoboTwin~2.0 Clean2Random and from 19.0\% to 91.0\% on RMBench, highlight the potential of semantic post-training for unlocking the controllability and compositional generalization of pretrained WAMs.

\end{abstract}

\section{Introduction}
\label{sec:intro}

A world-action model (WAM) learns a joint distribution over future video and robot actions given the current observation and a language instruction~\cite{wang2026openwam,ye2026dreamzero}. While large-scale pretraining equips WAMs with rich priors over visual dynamics and physical interactions, existing models are predominantly trained with coarse, task-level instructions. This flat supervision mismatches the inherently hierarchical semantic structure of robotic manipulation, which naturally decomposes from tasks into object-centric subtasks~\cite{shiarlis2018taco} and further into elementary atomic actions (e.g., \emph{reach}, \emph{grasp}, \emph{move}, and \emph{release}). Consequently, pretrained skills often remain entangled with specific task contexts: acquiring manipulation capabilities does not guarantee the ability to flexibly invoke and compose them through language~\cite{ji2026beyond}.

To bridge this granularity gap, recent studies have explored finer-grained semantic supervision through subtasks and atomic actions~\cite{li2026wallwm,sun2026atomvla,zhang2026atomicvla}, with some incorporating such supervision directly into large-scale pretraining~\cite{li2026wallwm,you2026kairos}. However, acquiring high-quality, fine-grained annotations at foundation-model scale is costly and difficult to scale~\cite{blank2025scaling}. Is such detailed supervision necessary throughout pretraining? Large language models (LLMs) offer an alternative perspective: pretraining on massive amounts of relatively inexpensive data establishes broad foundational capabilities, while supervised fine-tuning (SFT) on a considerably smaller set of curated instruction-response pairs makes these capabilities accessible through language~\cite{zhou2023lima}. We hypothesize that a similar principle applies to WAMs. Through large-scale video-action prediction, WAMs can already internalize broad physical priors and embodied motion skills without explicit supervision over individual primitives. Rather than imposing dense semantic supervision at pretraining scale, we explore fine-grained semantic alignment as a form of supervised post-training, aiming to elicit and steer pretrained manipulation capabilities through language instructions.

The key question then becomes: at which semantic granularity should such alignment be performed? Atomic actions provide a natural unit for establishing explicit correspondence between language and physical behavior, making individual manipulation capabilities directly accessible and controllable~\cite{belkhale2024rth}. However, executing purely at the atomic level typically requires frequent intervention from a high-level planner to coordinate consecutive primitives, introducing considerable inference overhead. Subtask-level execution offers greater autonomy, yet directly aligning the model at this coarser granularity tends to encourage the reproduction of familiar behavioral patterns rather than precise adherence to individual atomic instructions. Meanwhile, simply mixing both granularities risks interference between their distinct learning objectives. We argue that the appropriate granularity for semantic grounding need not coincide with that for autonomous execution; instead, fine-grained instruction following and compositional execution can be established progressively.

Inspired by ancient Greek atomism, we introduce \mbox{\textbf{Democritus}}, an atomic-to-compositional semantic post-training paradigm for WAMs. Just as atoms combine to form higher-order structures, Democritus grounds elementary manipulation primitives in language before organizing them into composite behaviors. In the first stage, \emph{atomic grounding}, we align individual atomic instructions with their corresponding video-action segments within explicit atomic boundaries, establishing fine-grained controllability over pretrained manipulation capabilities. In the second stage, \emph{compositional grounding}, we train the model on subtask-level chunks that span consecutive primitives while conditioned on a fixed sequence of atomic instructions throughout the subtask. Under this supervision, the WAM learns to compose atomic skills, model inter-primitive transitions, and implicitly ground its execution progress in the current observation---enabling autonomous subtask execution without external step-by-step guidance.

Autonomous subtask execution further requires the model to determine not only how to execute an instruction sequence, but also when to stop. Since standard WAMs typically generate fixed-length video-action chunks, their prediction horizons do not necessarily align with variable-duration semantic subtask boundaries~\cite{li2026wallwm}. To resolve this mismatch, we introduce a \emph{state-preserving continuous end-of-sequence} signal (SP-EOS), which encodes subtask termination by repeating the terminal video frame and action target over the remaining steps of a chunk. Rather than relying on auxiliary prediction heads or external progress monitors~\cite{gu2026harnesswam,lei2026sparkvla}, this formulation enables the WAM to express semantic termination within its native generative outputs without modifying the underlying architecture. At inference time, detecting this stationary pattern allows the system to truncate the predicted chunk at the semantic endpoint, execute the valid action prefix, and return control to the high-level planner.

Together, these components establish a clean semantic interface between off-the-shelf vision-language models (VLMs) and pretrained WAMs, allowing each to operate at its natural granularity%
. The VLM leverages its rich prior knowledge for task understanding and strategic planning~\cite{shi2025hirobot}, issuing an ordered sequence of grounded atomic instructions for each subtask. The WAM translates these instructions into continuous physical interactions and autonomously executes the subtask until SP-EOS is detected. Upon regaining control, the VLM verifies the observed outcome, updates its execution history, and decides whether to resume execution, advance to the next subtask, or reflectively revise the plan upon failure. This division of labor realizes our central principle: \emph{learn atomically, execute compositionally, and plan semantically}.

\noindent\textbf{Contributions.}
\begin{enumerate}[label=\Roman*.,leftmargin=*,topsep=2pt,itemsep=2pt,parsep=0pt]

    \item \textbf{Atomic-to-Compositional Semantic Post-training.}
    We propose a two-stage post-training paradigm that uses only downstream demonstrations to first ground pretrained manipulation capabilities in fine-grained atomic instructions, and subsequently learn compositional execution and implicit progress grounding at the subtask level.

    \item \textbf{State-Preserving Continuous Termination.}
    We introduce SP-EOS, which enables WAMs to express semantic termination within their native generative outputs, bridging fixed-horizon world-action generation and variable-duration subtask execution without architectural modifications.

    \item \textbf{Effective and Generalizable WAM Alignment.}
    Without increasing robot demonstrations or WAM training budgets, Democritus consistently outperforms task-level SFT across LIBERO, RoboTwin~2.0, and RMBench---achieving +22.3 percentage points on Clean2Random (randomized) and +72.0 on RMBench over OpenWAM~\cite{wang2026openwam}---while generalizing across distinct WAM backbones (OpenWAM and LingBot-VA~\cite{li2026lingbotva}) and enabling flexible skill recomposition and failure recovery.

\end{enumerate}

\section{Related Work}
\label{sec:related}

\subsection{World-Action Models}

World-Action Models (WAMs) have emerged as a promising paradigm for robotic manipulation by leveraging the spatiotemporal and physical priors of large-scale video generative models. Unlike conventional vision-language-action (VLA) models that directly map observations and language instructions to actions~\cite{zitkovich2023rt2,kim2025openvla,black2025pi0}, WAMs incorporate predictive modeling of the physical world into action generation. Early efforts, such as UniPi~\cite{du2023learning}, formulate robotic control as language-conditioned video generation followed by action extraction, while subsequent works~\cite{shen2025videovla,bi2026motus,ye2026dreamzero,yuan2026fastwam} integrate world modeling and action prediction within unified generative frameworks. Recent studies further explore large-scale embodied pretraining, demonstrating substantial improvements in downstream manipulation capabilities~\cite{li2026lingbotva} and out-of-domain generalization~\cite{wang2026openwam}. However, strong physical priors do not automatically translate into precise language steerability~\cite{ji2026beyond}. Building on these advances, we investigate how semantic post-training can unlock pretrained WAM capabilities for fine-grained instruction following and compositional execution.

\subsection{Behavioral Granularity and Semantic Alignment}

Beyond task-level supervision, recent work explores finer-grained behavioral abstractions---ranging from individual atomic actions to composite subtasks---to improve skill reuse and instruction following. One line of work incorporates fine-grained semantic supervision directly into large-scale WAM pretraining, such as event-aligned pretraining in WALL-WM~\cite{li2026wallwm} and hierarchical instruction trees in Kairos~3.2~\cite{you2026kairos}, which improves steerability but incurs substantial annotation costs at pretraining scale. Another line explores atomic skill representations and steerable control in VLAs and WAMs, including language-based action hierarchies~\cite{belkhale2024rth}, mixed-granularity steerable VLA policies~\cite{chen2026steerable}, specialized MoE or RL-based atomic skill post-training~\cite{zhang2026atomicvla,sun2026atomvla}, and fine-tuning a high-level reasoner over a frozen WAM for local atomic-motion guidance~\cite{shi2026atomicwam}.

Complementary to these efforts, Democritus directly post-trains the WAM itself via supervised fine-tuning on downstream demonstrations, leveraging its pretrained embodied priors without dense pretraining annotations, architectural changes, or reasoner fine-tuning. Rather than mixing behavioral granularities or treating them as interchangeable forms of supervision, Democritus assigns them distinct, sequential learning objectives: grounding manipulation capabilities in atomic instructions before composing them into autonomously executable subtasks.

\subsection{Hierarchical Execution and Semantic Termination}

Combining high-level reasoning with low-level physical control is widely studied in hierarchical and dual-system manipulation, where foundation models decompose tasks, monitor progress, or recover from failures while low-level policies execute continuous actions~\cite{ichter2023saycan,huang2023inner,shi2025hirobot,zhu2026dswam}. For WAM-based executors, a central challenge in this paradigm is aligning fixed-horizon video-action generation with variable-duration semantic subtasks so that control can be reliably handed back to the high-level planner.

Existing approaches address semantic termination through external progress monitors or subtask backtracking~\cite{ma2026cyclevla,gu2026harnesswam}, or by introducing auxiliary stop-prediction heads, agentic control tokens, and event-aligned modules~\cite{lei2026sparkvla,cao2026law,yang2026eventaligned}. In contrast, Democritus embeds semantic termination directly into supervised post-training via a state-preserving continuous EOS. This enables pretrained WAMs to signal subtask completion within their native video-action outputs without architectural modifications, facilitating autonomous compositional execution and clean control handoff to a high-level VLM.

\begin{figure*}[!t]
  \centering
  \includegraphics[width=0.96\linewidth]{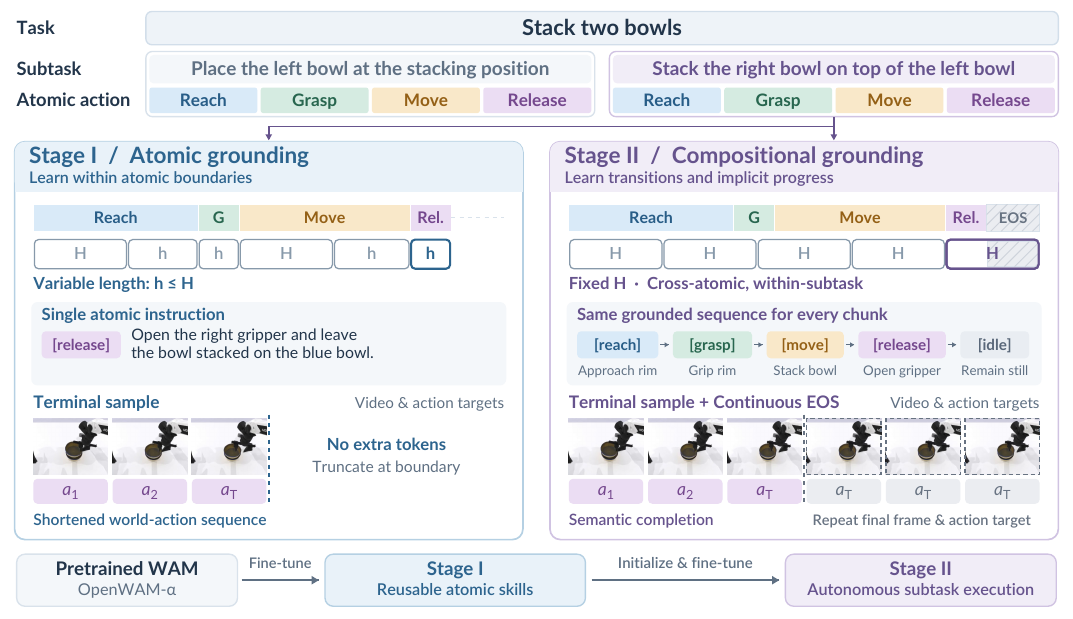}
  \caption{\textbf{Atomic-to-compositional learning.} Stage I conditions variable-length video-action chunks on individual atomic instructions, truncating tokens at atomic boundaries. Stage II conditions fixed-length chunks on the same complete instruction sequence within each subtask, allowing cross-atomic transitions. At subtask completion, repeated terminal video frames and action targets encode a state-preserving EOS. The WAM is fine-tuned sequentially without architectural changes.}
  \label{fig:method}
\end{figure*}

\section{Method}
\label{sec:method}

\subsection{Overview}
\label{sec:overview}

\begin{figure*}[!t]
  \centering
  \includegraphics[width=0.90\linewidth]{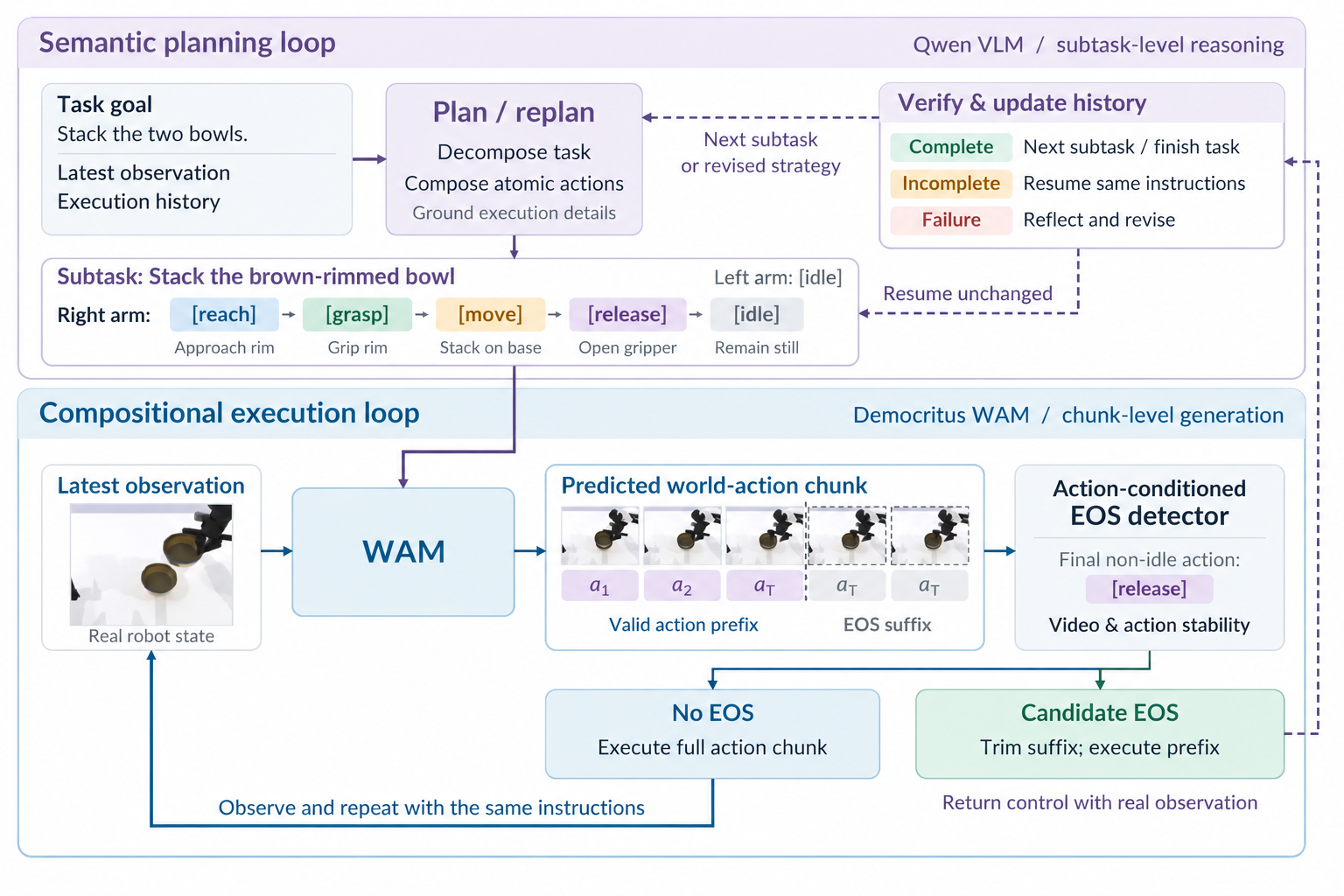}
  \caption{\textbf{VLM-WAM hierarchical inference.} The VLM plans subtasks as ordered atomic instruction sequences, and the WAM executes successive chunks conditioned on the same sequence. Upon detecting a candidate EOS, the system trims the stationary suffix, executes the valid prefix, and returns control to the VLM for verification, continued execution, or reflective replanning.}
  \label{fig:hierarchical_inference}
\end{figure*}

As illustrated in \cref{fig:method,fig:hierarchical_inference}, Democritus is a semantic post-training paradigm that aims to transform pretrained WAMs into fine-grained instruction-following and compositional physical executors. Rather than modifying the model architecture or introducing dense semantic supervision during large-scale pretraining, we leverage the embodied priors of existing WAMs and progressively align them with language at different semantic granularities. In the first stage, atomic grounding establishes fine-grained controllability by aligning individual manipulation behaviors with atomic instructions. In the second stage, compositional grounding enables the model to organize these grounded capabilities into executable subtasks with semantic termination. During inference, a high-level VLM plans subtasks as ordered sequences of atomic instructions, while the WAM autonomously executes each sequence until a candidate termination is detected. This division of responsibilities enables low-frequency semantic reasoning and continuous physical execution.

Formally, given the current observation $o_t$ and a language condition $c$, a WAM jointly predicts a chunk of future video and actions:
\begin{equation}
    (\hat{V}_t,\hat{A}_t)
    \sim p_\theta(V_t,A_t \mid o_t,c),
    \label{eq:wam}
\end{equation}
where $\theta$ denotes the model parameters, and $\hat{V}_t$ and $\hat{A}_t$ denote the predicted video and action sequences, respectively. Taking OpenWAM~\cite{wang2026openwam} as our pretrained backbone, we retain its generative formulation and architecture throughout post-training and inference, and instead reformulate the semantic supervision through which its manipulation capabilities are grounded, composed, and terminated.

\subsection{Atomic-to-Compositional Post-training}
\label{sec:curriculum}

\paragraph{Semantic Action Decomposition.}
We establish a predefined vocabulary of semantically distinct atomic actions, each characterized by a consistent manipulation semantics and explicit annotation boundaries. Atomicity is determined by the semantics of physical interactions rather than their temporal duration. Our vocabulary comprises 20 predefined action types and a fallback category for otherwise uncovered behaviors. For instance, \texttt{reach} preceding a grasp ends when the gripper begins to close, whereas \texttt{grasp} ends when the object is securely held. The complete vocabulary and annotation criteria are provided in the supplementary material (Appendices~\ref{app:taxonomy} and~\ref{app:annotation}).

Given a demonstration, we decompose its constituent subtasks into atomic action segments. Each atomic action instance is represented as
\begin{equation}
    u_i = (\alpha_i, \ell_i, s_i, e_i),
\end{equation}
where $\alpha_i \in \mathcal{C}$ denotes the atomic action type, $\ell_i$ is the grounded language instruction specifying its interaction context, and $s_i$ and $e_i$ denote its temporal boundaries. A subtask $S$ comprising $K$ atomic actions is thus associated with an ordered instruction sequence
\begin{equation}
    L_S = (\ell_1, \ell_2, \ldots, \ell_K).
\end{equation}
This hierarchical representation allows us to derive both atomic-level and subtask-level supervision from the same demonstrations, providing the foundation for semantic post-training at distinct behavioral granularities.

\paragraph{Stage I: Atomic Grounding.}
Starting from a pretrained WAM, we first seek to make its manipulation capabilities explicitly accessible through fine-grained language instructions. Although large-scale world-action pretraining provides rich embodied priors, the correspondence between individual manipulation behaviors and their semantic descriptions may remain insufficiently established. Given an annotated atomic action instance $u_i$, we condition the WAM on its grounded instruction $\ell_i$ and learn the corresponding video-action distribution:
\begin{equation}
    p_{\theta}(V_t,A_t \mid o_t,\ell_i).
\end{equation}
To ensure that each training sample is semantically aligned with its atomic instruction, we partition atomic segments into chunks of at most the nominal prediction horizon $H$. When the remaining duration $R_t$ is shorter than $H$, we dynamically adjust the number of video and action tokens and their corresponding supervision targets to cover only the remaining interval, yielding an effective training horizon of $h_t=\min(H,R_t)$.

By strictly confining each training chunk to a single atomic action, we decouple semantic grounding from behavioral composition. Semantically consistent actions across different tasks provide shared supervision, enabling the model to ground and refine its manipulation capabilities independently of their surrounding task context. This stage establishes a set of reusable, language-controllable manipulation primitives for subsequent compositional grounding.

\paragraph{Stage II: Compositional Grounding.}
While atomic grounding establishes fine-grained controllability, autonomous execution requires the model to compose these grounded capabilities into coherent behaviors. Building upon the atomic grounding established in Stage I, we further train the WAM at the subtask level. Each training chunk is conditioned on the complete ordered sequence of atomic instructions $L_S$:
\begin{equation}
    p_{\theta}(V_t,A_t \mid o_t,L_S).
\end{equation}
Unlike Stage I, we restore the fixed prediction horizon $H$ and allow chunks to span consecutive atomic actions, enabling the model to learn transitions between manipulation primitives.

Importantly, the language condition $L_S$ remains unchanged across all chunks within a subtask. Without an explicit instruction index or a history of previous chunks, the WAM learns to associate the current physical state with the corresponding stage of the prescribed instruction sequence. We refer to this capability as \emph{implicit visual progress grounding}, which, together with skill composition, enables autonomous subtask execution without external intervention at individual atomic action boundaries.

\paragraph{State-Preserving Termination.}
While chunks may freely span atomic action boundaries, they should not extend execution beyond the semantic boundary of a subtask. This poses a fundamental challenge for fixed-horizon generation, as subtask completion may occur at an arbitrary position within a chunk. Inspired by the end-of-sequence (EOS) token in language models, we seek to embed termination semantics directly into the continuous generation space of WAMs. However, we empirically find that introducing artificial zero-vector targets leads to convergence difficulties during WAM post-training.

Instead, we represent semantic termination through the preservation of the terminal physical state. Specifically, for a training chunk whose subtask ends at step $\tau < H$, we construct its video-action targets as
\begin{equation}
    (\tilde{v}_j,\tilde{a}_j)=
    \begin{cases}
        (v_j,a_j), & 1\leq j\leq\tau,\\
        (v_\tau,a_\tau), & \tau<j\leq H,
    \end{cases}
    \label{eq:eos}
\end{equation}
where $(v_\tau,a_\tau)$ denotes the terminal video frame and action target. By repeatedly supervising the model with the terminal state, we encode a physically meaningful EOS pattern within its native video-action outputs.

This formulation treats termination as a property of generation rather than an auxiliary prediction target, allowing the WAM to express variable-duration semantic execution within fixed-horizon generation without modifying its architecture.

\subsection{VLM-WAM Hierarchical Inference}
\label{sec:handoff}

Through atomic-to-compositional post-training, the WAM becomes a language-controllable physical executor capable of autonomous subtask execution, providing a natural interface for high-level VLM planning. At inference time (\cref{fig:hierarchical_inference}), the VLM takes the overall task goal, the latest observation, and the execution history as input to plan the next subtask, represented as an ordered sequence of grounded atomic instructions $L_S$ (Appendix~\ref{sec:vlm_planning}). The WAM autonomously executes the subtask by generating successive video-action chunks conditioned on the same instruction sequence. To identify the continuous EOS, we monitor the temporal stability of the predicted actions and video frames under specific criteria and thresholds. Once an EOS is detected, the stationary suffix is truncated, and control is returned to the VLM after executing the preceding actions.

The VLM then verifies subtask completion based on the latest observation. Upon successful completion, it proceeds to plan the next subtask. If the detected EOS corresponds to an intermediate pause, the WAM resumes execution under the original instruction sequence. If execution fails, the VLM reflects on the observed outcome and revises the instruction sequence for another attempt. Throughout execution, the VLM records previously executed subtasks, their corresponding atomic instruction sequences, and execution outcomes in its memory, enabling history-aware planning in long-horizon manipulation and reflective failure recovery.
\section{Experiments}
\label{sec:experiments}

\subsection{Main Results}
\label{sec:main_results}

\begingroup
\spaceskip=0.3333em plus 0.167em minus 0.125em
We evaluate Democritus on four benchmark settings: LIBERO~\cite{liu2023libero}, RoboTwin 2.0 Full and Clean2Random~\cite{chen2026robotwin}, and RMBench~\cite{chen2026rmbench}, covering general manipulation, environmental generalization, and memory-dependent long-horizon tasks. To evaluate the effectiveness of semantic post-training, we use OpenWAM~\cite{wang2026openwam} as both our pretrained backbone and primary baseline. Across all benchmark settings, Democritus retains the same WAM architecture and pretrained initialization, using the same robot demonstrations and identical training budgets as OpenWAM. The comparison thus focuses on how pretrained manipulation capabilities are grounded, composed, and executed, rather than differences in model architecture, pretraining, or demonstration scale. We adopt the reported OpenWAM results for LIBERO and both RoboTwin settings and reproduce OpenWAM on RMBench under the same nominal training protocol.
\par\endgroup

\begin{table*}[!htbp]
  \centering
  \caption{\textbf{Task success rates (\%) across manipulation benchmarks.}
  Bold and underlined scores indicate the best and second-best results in each column, respectively. Parentheses show gains over OpenWAM-$\alpha$ in percentage points.}
  \label{tab:main_results}
  \small
  \newcommand{\ppgain}[1]{\makebox[0pt][l]{\hspace{.18em}{\scriptsize\color[HTML]{B45309}(+#1)}}}
  \newcommand{\methodref}[1]{\,{\scriptsize\cite{#1}}}
  \renewcommand{\arraystretch}{1.14}
  \setlength{\tabcolsep}{0pt}
  \resizebox{\linewidth}{!}{%
  \begin{tabular}{lccclcc@{\hspace{4pt}}clc@{\hspace{4pt}}}
    \cmidrule[\heavyrulewidth]{1-3}\cmidrule[\heavyrulewidth]{5-7}\cmidrule[\heavyrulewidth]{9-10}
    \makebox[71pt][l]{Method} & \makebox[45pt]{LIBERO} & \makebox[82pt]{RoboTwin~2.0 Full}
    & \hspace{10pt} &
    \makebox[73pt][l]{Method} &
    \multicolumn{2}{c}{%
      \begin{tabular}[c]{cc}
        \multicolumn{2}{c}{RoboTwin Clean2Random} \\
        \cmidrule{1-2}
        \makebox[47pt]{Clean} & \makebox[70pt]{Randomized}
      \end{tabular}%
    }
    & \hspace{10pt} &
    \makebox[73pt][l]{Method} & \makebox[70pt]{RMBench} \\
    \cmidrule{1-3}\cmidrule{5-7}\cmidrule{9-10}
    $\pi_{0.5}$\methodref{physicalintelligence2025pi05} & 96.9 & 79.75 &&
    GigaBrain-0.7\methodref{gigabrain2026gigabrain07} & \makebox[47pt]{66.8} & \makebox[70pt]{67.9} &&
    $\pi_{0.5}$\methodref{physicalintelligence2025pi05} & 10.4 \\
    Fast-WAM\methodref{yuan2026fastwam} & 97.6 & 91.85 &&
    $\pi_{0.5}$\methodref{physicalintelligence2025pi05} & 70.7 & 46.0 &&
    Mem-0\methodref{chen2026rmbench} & 42.0 \\
    LingBot-VA\methodref{li2026lingbotva} & 98.5 & 92.24 &&
    Fast-WAM\methodref{yuan2026fastwam} & 77.8 & 1.9 &&
    MemoryWAM\methodref{yang2026memorywam} & 83.0 \\
    Qwen-RM\methodref{yuan2026qwenrobotmanip} & 99.2 & 93.85 &&
    4D-WAM\methodref{yang2026fourDwam} & 81.5 & 41.8 &&
    Emb.-Harness\methodref{fan2026embodiedharness} & \underline{94.4} \\
    ABot-M0.5\methodref{chen2026abotm05} & \underline{99.4} & \underline{94.1} &&
    Qwen-RM\methodref{yuan2026qwenrobotmanip} & 84.7 & \underline{69.4} &&
    BridgeVLA++\methodref{li2026bridgevlaplus} & \textbf{96.0} \\
    \cmidrule{1-3}\cmidrule{5-7}\cmidrule{9-10}
    OpenWAM-$\alpha$\methodref{wang2026openwam} & 99.3 & 93.6 &&
    OpenWAM-$\alpha$\methodref{wang2026openwam} & \underline{89.4} & 48.7 &&
    OpenWAM-$\alpha$\methodref{wang2026openwam} & 19.0 \\
    \textbf{Democritus} & \textbf{99.6}\ppgain{0.3} & \textbf{97.8}\ppgain{4.2} &&
    \textbf{Democritus} & \textbf{93.5}\ppgain{4.1} & \textbf{71.0}\ppgain{22.3} &&
    \textbf{Democritus} & 91.0\ppgain{72.0} \\
    \cmidrule[\heavyrulewidth]{1-3}\cmidrule[\heavyrulewidth]{5-7}\cmidrule[\heavyrulewidth]{9-10}
  \end{tabular}%
  }
\end{table*}

As shown in \cref{tab:main_results}, Democritus consistently improves upon conventional task-level fine-tuning across all benchmark settings. On LIBERO and RoboTwin 2.0 Full, where OpenWAM already achieves strong performance, Democritus further improves success rates to 99.6\% and 97.8\%, respectively. More pronounced gains emerge in Clean2Random, where training demonstrations are restricted to clean environments. Democritus improves the success rate in randomized environments from 48.7\% to 71.0\%, demonstrating improved utilization of the available demonstrations and environmental generalization. On RMBench, Democritus improves the success rate from 19.0\% to 91.0\%, highlighting how fine-grained instruction following and compositional execution allow the WAM to better exploit the reasoning capabilities of a high-level VLM. These results demonstrate that structured semantic post-training, together with hierarchical inference, can substantially enhance the capabilities of an existing WAM without increasing its model capacity or the amount of robot demonstrations.

\subsection{Why Align Atomically Before Composing?}
\label{sec:training_analysis}

\begin{figure*}[p]
  \begin{minipage}[c][0.995\textheight][c]{\textwidth}
    \centering
    \includegraphics[width=\linewidth]{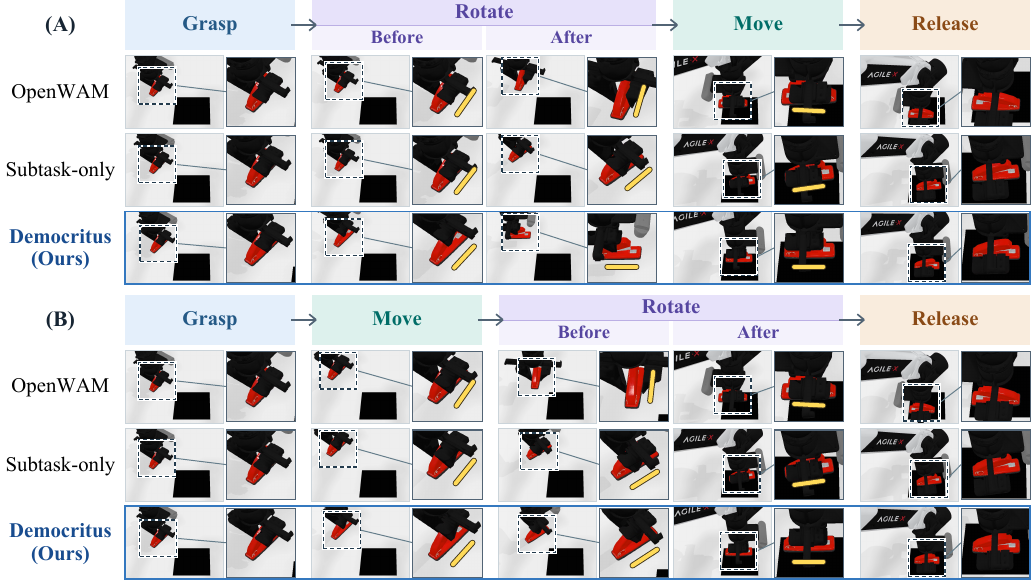}\par
    \vspace{6pt}
    \includegraphics[width=\linewidth]{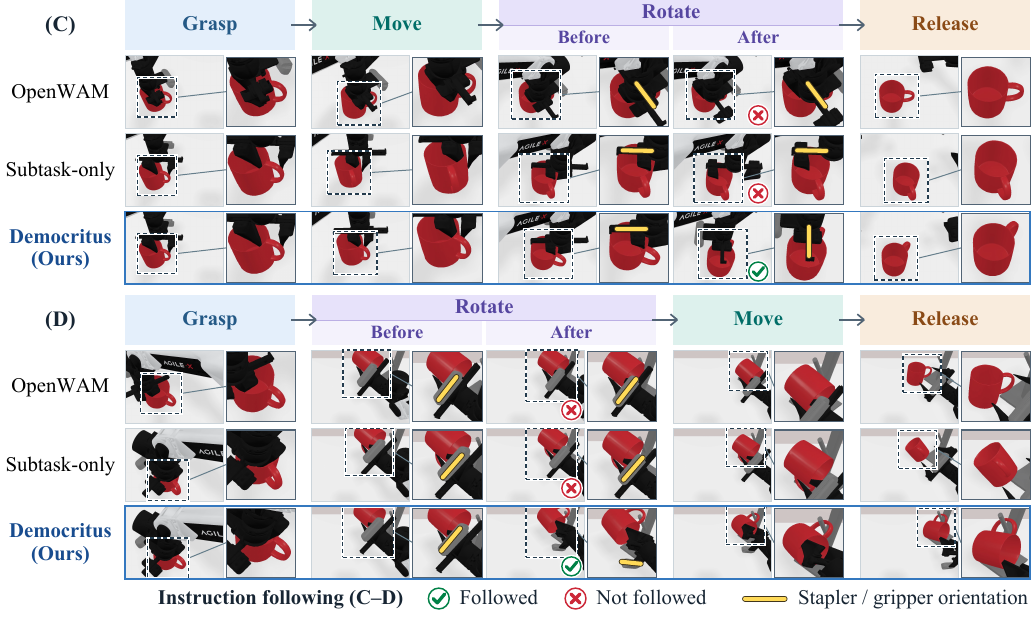}
    \caption{\textbf{Atomic action composition.}
    The column headings show the requested action order. (A--B) The robot is instructed to rotate the stapler before or after moving it to the black pad. (C--D) The left arm is instructed to move the mug first and the right arm to rotate it first.
    \emph{Before} and \emph{After} show representative frames around the requested rotation. Yellow lines indicate the approximate orientation of the stapler (A--B) or gripper (C--D) in the image. Checks and crosses assess only the requested mug rotation in (C--D).}
    \label{fig:atomic_composition}
  \end{minipage}
\end{figure*}

\begin{figure*}[!t]
  \centering
  \includegraphics[width=\textwidth]{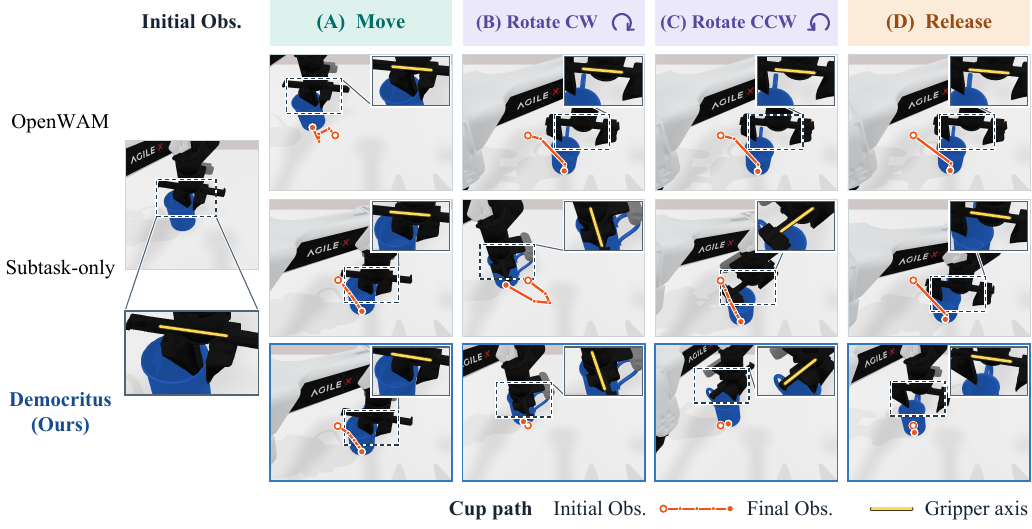}
  \caption{\textbf{Atomic instruction following.} With the cup held in the same initial pose, each method is evaluated on four independent atomic commands (A)--(D); each panel shows the final frame and the 5-frame cup-base trajectory (orange). Compared with the baselines, Democritus executes each command more faithfully and keeps the cup closer to its initial position during rotations in (B) and (C).}
  \label{fig:blue_cup_atomic}
\end{figure*}

\begin{table}[!htb]
    \centering
    \caption{\textbf{Ablation of post-training strategies on RoboTwin 2.0 Clean2Random.}
    All variants use the same pretrained initialization, robot demonstrations, and nominal training budget. Success rates are reported in percentages.}
    \label{tab:training_ablation}
    \setlength{\tabcolsep}{4pt}
    \renewcommand{\arraystretch}{1.12}
    \small
    \begin{tabular}{@{}lccc@{}}
        \toprule
        Training Strategy & Clean & Random & Avg. \\
        \midrule
        Task-level (OpenWAM) & 89.4 & 48.7 & 69.0 \\
        \midrule
        Subtask-only & \underline{91.8} & \underline{62.3} & \underline{77.1} \\
        Mixed-granularity & 90.2 & 57.0 & 73.6 \\
        Two-stage (Ours) & \textbf{93.5} & \textbf{71.0} & \textbf{82.3} \\
        \bottomrule
    \end{tabular}
\end{table}

\paragraph{Effectiveness of progressive alignment.}
As shown in \cref{tab:training_ablation}, both subtask-only and mixed-granularity post-training improve upon task-level fine-tuning, suggesting the benefits of finer-grained semantic supervision. Interestingly, mixing atomic-level and subtask-level supervision performs worse than subtask-only training. One possible explanation is interference between their distinct learning objectives: atomic grounding establishes explicit correspondence between individual instructions and physical behaviors, whereas compositional grounding emphasizes transitions and continuity across atomic actions. Our two-stage paradigm achieves the best results in both environments, outperforming subtask-only training by 8.7 percentage points on randomized scenes. These results suggest that effective semantic post-training depends not only on the granularity of supervision, but also on how different grounding objectives are organized throughout training.

\paragraph{Atomic instruction following and composition.}
In \cref{fig:atomic_composition}(A), Democritus turns the stapler from diagonal to nearly horizontal near the pickup point, while both baselines begin moving it toward the pad during the turn. When the instruction order is reversed in (B), Democritus gradually rotates the stapler as it moves toward the black pad. The two Democritus rollouts end in similar poses, but the intermediate frames reveal where the rotation occurs.

After the left arm releases the mug in \cref{fig:atomic_composition}(C), the handle points right with OpenWAM, downward with subtask-only training, and toward the upper right with Democritus. In (D), Democritus turns the handle toward the hook before the final approach. The hook passes through the handle and supports the mug after release.

In \cref{fig:blue_cup_atomic}(B) and (C), reversing the rotation instruction changes the direction of the turn for both Democritus and the subtask-only baseline. The cup stays closer to its initial position with Democritus in both cases. See Appendix~\ref{app:instruction-following} for further examples.

\subsection{How Reliably Can WAMs Terminate Subtask Execution?}
\label{sec:eos_analysis}

Statistics from our demonstrations show that a subtask contains six chunks or four atomic actions on average. Executing one atomic action at a time would therefore require the system to detect each action boundary and invoke the VLM frequently, increasing inference overhead. Our compositional grounding instead enables autonomous subtask execution, with high-level planning invoked only at subtask boundaries under normal operation. To support this autonomy, the WAM must acquire the ability to signal semantic termination through post-training. In our preliminary experiments, we find that training with a zero-vector EOS leads to convergence difficulties, whereas our state-preserving EOS enables stable convergence.

\begin{figure}[!htbp]
  \centering
  \includegraphics[width=\columnwidth]{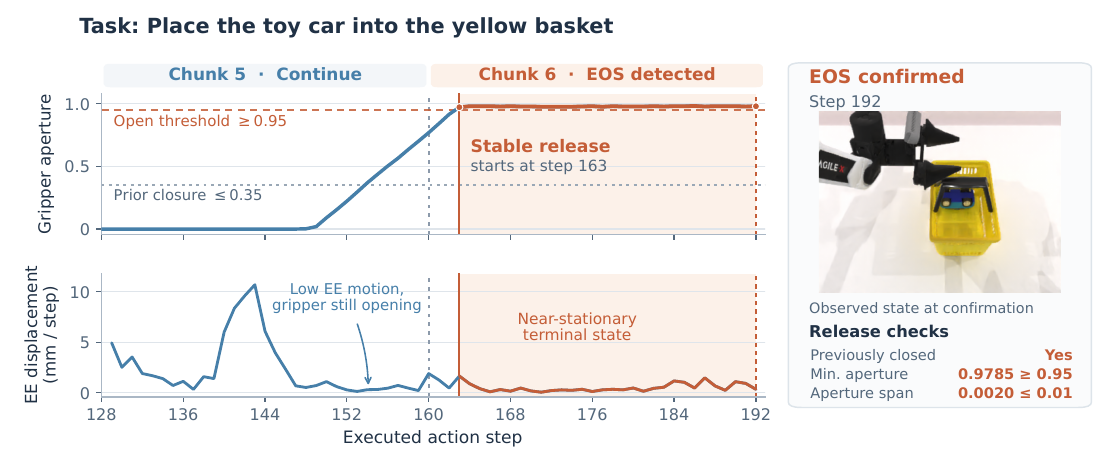}
  \caption{\textbf{Action-conditioned EOS detection for release.} Low end-effector (EE) motion during Chunk 5 does not indicate completion because the gripper is still opening. The stable release begins at step 163, and EOS is confirmed at step 192 after the gripper satisfies the open-state and stability criteria.}
  \label{fig:eos_detection}
\end{figure}

\begin{figure*}[p]
  \begin{minipage}[c][0.995\textheight][c]{\textwidth}
    \centering
    \includegraphics[width=\linewidth]{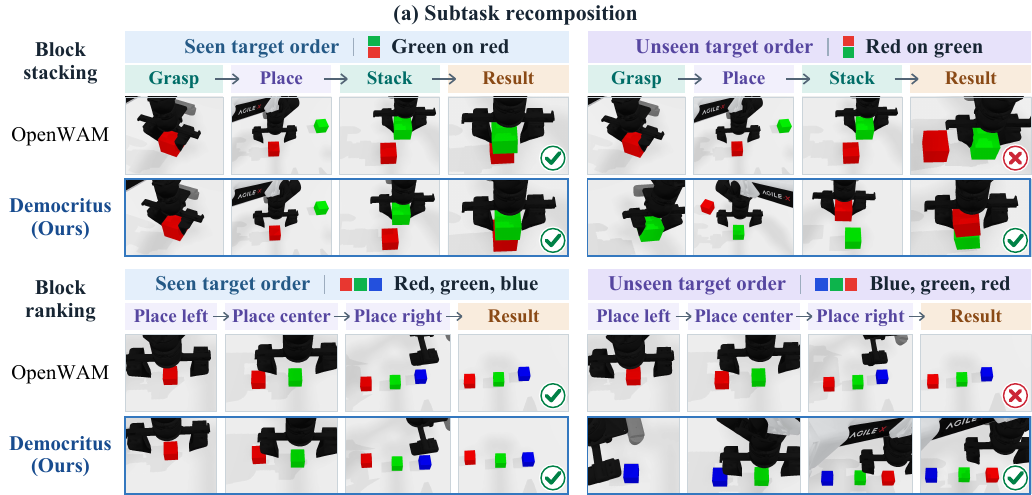}\par
    \vspace{3pt}
    \includegraphics[width=\linewidth]{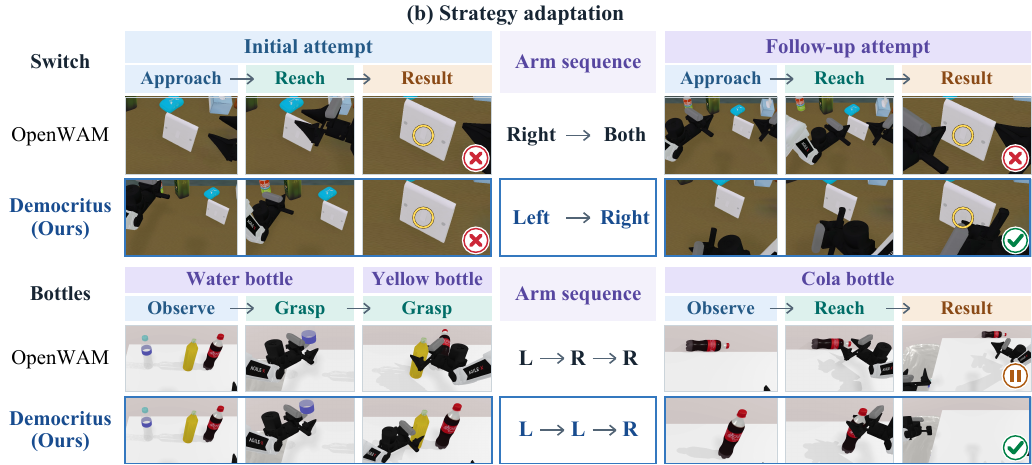}\par
    \vspace{3pt}
    \includegraphics[width=\linewidth]{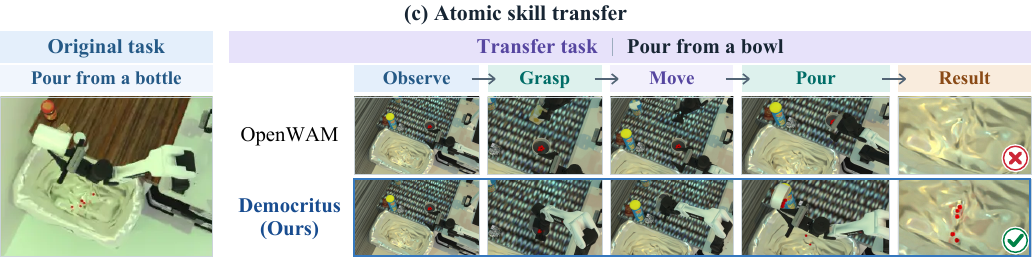}
    \caption{\textbf{Generalization across tasks, strategies, and objects.} (a) Both methods reproduce the familiar orders in block stacking and ranking. Only Democritus achieves both unseen goals, stacking red on green and arranging the blocks blue, green, red from left to right. (b) Democritus switches arms to toggle the switch (yellow circle). Its revised strategy uses the left arm (L) for the yellow bottle, leaving the cola upright for the right arm (R). (c) Democritus transfers the pouring skill from a bottle to a bowl. The tray close-ups show that only Democritus pours the red beads into the tray.}
    \label{fig:generalization}
  \end{minipage}
\end{figure*}

While the WAM learns to signal termination through state-preserving generation, detecting such signals requires distinguishing semantic completion from intermediate pauses. Using a uniform stability threshold, we obtain an EOS recall of 85\% and a false discovery rate (FDR) of 30\%. Upon closer examination, we find that most subtasks end with a small subset of manipulation action types, such as \texttt{release} and \texttt{move}. Since the final non-idle atomic action is explicitly specified in the instruction sequence, we exploit its semantics to establish action-specific detection criteria and thresholds. For instance, a stationary end effector alone is insufficient to indicate the completion of a \texttt{release}; the gripper must also reach and maintain an open configuration, as illustrated in \cref{fig:eos_detection}. This improves EOS recall to 97\% while reducing FDR to 14\%. Remaining false detections are handled through VLM verification, allowing the WAM to resume execution when necessary.

\subsection{How Far Can Democritus Generalize?}
\label{sec:generalization}

Beyond improving performance on demonstrated tasks, semantic post-training aims to make manipulation capabilities accessible for flexible reuse. We investigate this property across three levels of behavioral abstraction.

\paragraph{Subtask recomposition.}
By treating subtasks as reusable execution units, Democritus can accomplish novel task goals through different combinations of familiar subtasks. As shown in \cref{fig:generalization}(a), the model can stack blocks in previously unseen color orders by rearranging learned pick-and-place behaviors, without requiring demonstrations of each specific task configuration. In RoboTwin's \texttt{blocks\_ranking\_rgb} task, the demonstrated order is red, green, blue from left to right. When asked to reverse the order, Democritus places blue on the left, green in the center, and red on the right. OpenWAM repeats the demonstrated order. This helps explain our substantial gains on RMBench, where high-level reasoning can be delegated to the VLM, while the language-grounded WAM provides the controllability required to execute novel task plans.

\paragraph{Strategy adaptation.}
Beyond recombining subtasks, Democritus allows the VLM to adapt how individual manipulation capabilities are invoked according to the current environment. Given the position and orientation of the target object, the VLM can specify appropriate execution details, such as arm selection and approach direction, through grounded atomic instructions. When an initial strategy fails, the VLM can reason about the observed outcome and revise these instructions to explore alternative strategies. In \cref{fig:generalization}(b), the left arm stops short of the switch. The VLM revises the plan to use the right arm, which successfully toggles the switch. Democritus clears the table by grasping the water and yellow bottles in sequence with its left arm, then the cola bottle with its right. Such fine-grained controllability enables high-level reasoning to translate into adaptive physical behaviors, facilitating strategy generalization and failure recovery.

\paragraph{Atomic skill transfer.}
At the atomic level, Democritus can invoke familiar manipulation capabilities in novel object contexts. As shown in \cref{fig:generalization}(c), Democritus learns to pour from bottles during post-training and transfers this skill to a bowl. This example suggests that atomic grounding can facilitate the reuse of manipulation capabilities beyond the specific object-motion associations encountered during post-training.

Together, these capabilities provide a qualitative explanation for the substantial improvements observed in Clean2Random and RMBench. They suggest that the benefits of semantic post-training extend beyond adapting a WAM to individual downstream tasks, enabling more flexible access to and composition of its manipulation capabilities. Importantly, our generalization paradigm builds upon the grounded vocabulary of atomic skills, rather than assuming the ability to execute entirely unseen manipulation primitives.

\section{Conclusion}

In this work, we present Democritus, an atomic-to-compositional post-training paradigm that aims to make the embodied capabilities of pretrained WAMs accessible through fine-grained language instructions. By grounding manipulation capabilities at the atomic level, learning compositional execution at the subtask level, and incorporating state-preserving continuous EOS, Democritus transforms a pretrained WAM into a controllable and autonomous physical executor, allowing the VLM to focus on high-level task understanding and strategic planning. Extensive experiments demonstrate improved instruction following, manipulation performance, generalization, and failure recovery without modifying the underlying WAM architecture or increasing the amount of robot demonstrations. Our findings suggest that fine-grained semantic alignment can be effectively established during supervised post-training, without requiring dense semantic annotations at pretraining scale. More broadly, we highlight the importance of assigning appropriate semantic granularities to capability grounding, physical execution, and high-level reasoning, enabling diverse robotic behaviors through the flexible reuse and composition of manipulation primitives.

{\small
\bibliographystyle{ieeenat_fullname}
\bibliography{references}
}
\clearpage
\appendix
\section{Training and Evaluation Settings}
\label{sec:training_settings}

\paragraph{Post-training configuration.}
We initialize Democritus from the pretrained OpenWAM-$\alpha$ checkpoint~\cite{wang2026openwam} and retain its underlying architecture and generative formulation. For fair comparison, we follow the dataset configurations and epoch-based fine-tuning schedules of OpenWAM on LIBERO and RoboTwin 2.0. For RMBench, both Democritus and our reproduction of OpenWAM are post-trained using 50 demonstrations per task for five epochs. As summarized in \cref{tab:benchmark_settings}, we allocate 60\% of the post-training epochs to atomic grounding and the remaining 40\% to compositional grounding. Both stages use the same demonstrations with different forms of semantic supervision.

\begin{table*}[!htbp]
    \centering
    \caption{\textbf{Benchmark-specific training and evaluation configurations.}
    Democritus follows the same demonstration budgets and epoch-based training schedules as OpenWAM, while progressively introducing atomic and compositional semantic supervision.}
    \label{tab:benchmark_settings}
    \small
    \setlength{\tabcolsep}{6pt}
    \renewcommand{\arraystretch}{1.15}
    \begin{tabular}{lcccc}
        \toprule
        Configuration
        & LIBERO
        & RoboTwin Full
        & Clean2Random
        & RMBench \\
        \midrule
        \multicolumn{5}{l}{\textit{Post-training configuration}} \\
        Number of tasks
        & 40 & 50 & 50 & 10 \\
        Clean demos per task
        & -- & 50 & 50 & 50 \\
        Randomized demos per task
        & -- & 500 & 0 & -- \\
        Total demonstrations
        & 1,693 & 27,500 & 2,500 & -- \\
        Total epochs
        & 10 & 5 & 5 & 5 \\
        Stage I epochs
        & 6 & 3 & 3 & 3 \\
        Stage II epochs
        & 4 & 2 & 2 & 2 \\
        \midrule
        \multicolumn{5}{l}{\textit{Evaluation configuration}} \\
        Evaluation trials per task per condition
        & 50 & 100 & 100 & 20 \\
        Evaluation conditions
        & Standard & Clean / Random & Clean / Random & Standard \\
        Total evaluation trials
        & 2,000 & 10,000 & 10,000 & 200 \\
        \bottomrule
    \end{tabular}
\end{table*}

\paragraph{Evaluation protocol.}
Following OpenWAM, we adopt task success rate (SR) as our primary evaluation metric. For LIBERO~\cite{liu2023libero}, we evaluate all 40 tasks across the Spatial, Object, Goal, and Long suites. For both RoboTwin 2.0 settings~\cite{chen2026robotwin}, we evaluate all 50 tasks under both clean and randomized conditions, reporting success rates separately for each condition and their average where applicable. For RMBench~\cite{chen2026rmbench}, we evaluate both Democritus and OpenWAM using 20 trials per task. All reported benchmark results are computed by averaging task success rates.

\paragraph{Training budget.}
Unlike conventional task-level fine-tuning, our semantic sample construction excludes chunks spanning consecutive subtasks and respects atomic boundaries during Stage I. Consequently, despite using the same number of training epochs, Democritus performs fewer optimization steps than OpenWAM. The improvements reported in our main experiments are therefore achieved through structured semantic post-training and hierarchical inference, without additional robot demonstrations, increased model capacity, or more optimization steps.

\section{Generalization Across WAM Backbones}
\label{app:cross_backbone}

To further investigate the generality of our semantic post-training paradigm, we extend Democritus to LingBot-VA~\cite{li2026lingbotva}, another representative WAM pretrained on large-scale embodied data. We conduct experiments on RoboTwin~2.0 under both the Full and Clean2Random settings. Both standard supervised fine-tuning (SFT) and Democritus use a total of 50,000 optimization steps. We follow the same two-stage semantic post-training procedure described in \curriculumref, without modifying the underlying model architecture.

\paragraph{Adaptation to autoregressive WAMs.}
LingBot-VA employs an autoregressive architecture that maintains temporal context across successive chunks through a KV cache. In inference setup, the model can attend to a history of up to 32 chunks. To accommodate our hierarchical execution framework, we retain the KV cache only within the current subtask and reset it whenever a new subtask begins. This allows the WAM to leverage local execution history while leaving long-term task memory and planning to the VLM.

\begin{table}[t]
    \centering
    \caption{\textbf{Semantic post-training on LingBot-VA.}
    Task success rates (\%) on RoboTwin~2.0.
    Full reports the average success rate across clean and
    randomized environments. The Full baseline is taken
    from LingBot-VA~\cite{li2026lingbotva}.}
    \label{tab:lingbot_va}
    \setlength{\tabcolsep}{6pt}
    \renewcommand{\arraystretch}{1.15}
    \small
    \begin{tabular}{lccc}
        \toprule
        & Full & \multicolumn{2}{c}{Clean2Random} \\
        \cmidrule(lr){2-2}
        \cmidrule(lr){3-4}
        Method & Avg. & Clean & Random \\
        \midrule
        Standard SFT & 92.2 & 70.4 & 31.4 \\
        Democritus (Ours)
        & \textbf{96.3} & \textbf{85.8} & \textbf{58.6} \\
        \midrule
        Improvement & +4.1 & +15.4 & +27.2 \\
        \bottomrule
    \end{tabular}
\end{table}

\paragraph{Results.}
As shown in \cref{tab:lingbot_va}, Democritus consistently improves manipulation performance across all evaluation conditions. The gains are particularly pronounced under Clean2Random, with the success rate in randomized environments reaching 58.6\% compared with 31.4\% under standard SFT. This observation is consistent with our findings on OpenWAM, where semantic
post-training yields larger improvements under limited training data and distribution shifts. These results demonstrate that the benefits of Democritus extend across WAM architectures with different temporal modeling mechanisms, supporting semantic post-training as a
general approach to improving the controllability and generalization of pretrained WAMs.
\section{Atomic Action Taxonomy and Annotation Boundaries}
\label{app:taxonomy}

\begin{figure}[!t]
  \centering
  \includegraphics[width=0.94\linewidth]{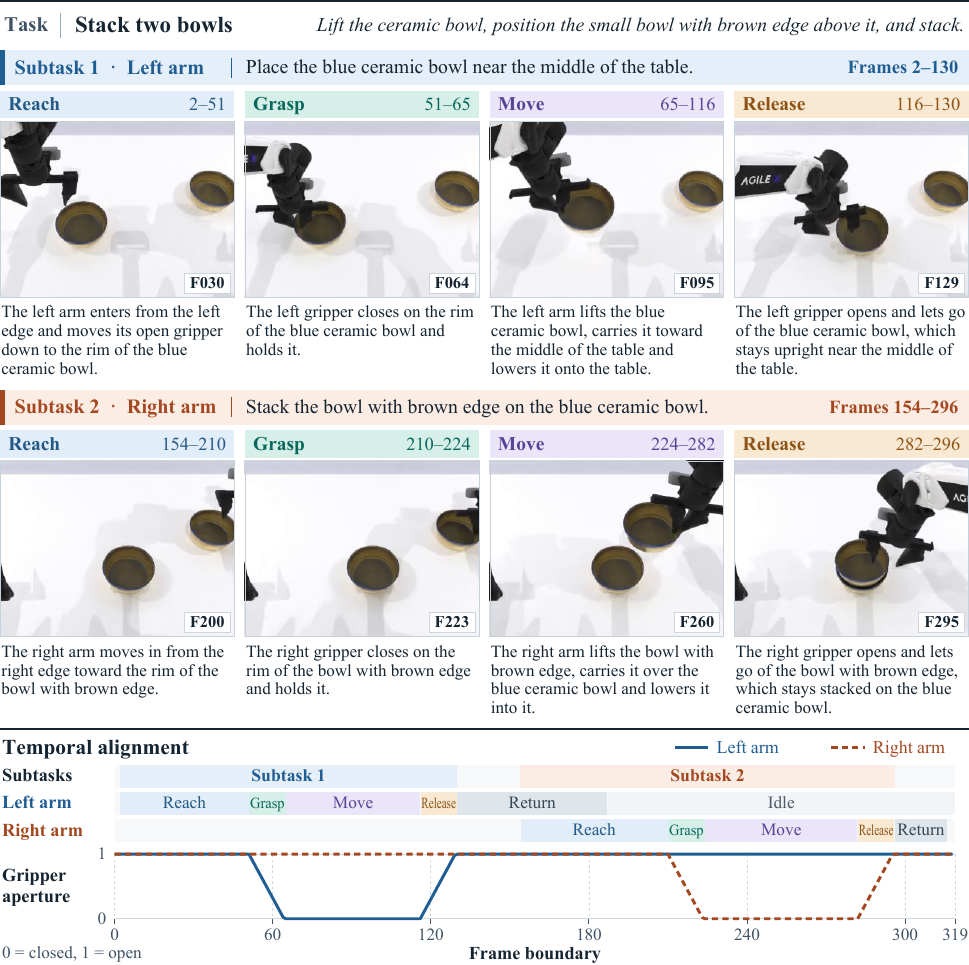}
  \caption{\textbf{An example of hierarchical semantic annotation.} A bowl-stacking demonstration is decomposed into two object-centric subtasks and their constituent atomic actions, with grounded descriptions and explicit frame boundaries. The bottom panel shows the temporal alignment of per-arm annotations with measured gripper apertures, including overlapping behaviors.}
  \label{fig:annotation_example}
\end{figure}

We define a vocabulary of 20 atomic action types and an additional fallback category, \texttt{other}, to accommodate manipulation behaviors not covered by the predefined types. Each atomic action is classified according to its physical interaction semantics, while its grounded language description specifies the acting arm, manipulated object, and relevant interaction target, as illustrated in \cref{fig:annotation_example}. Action boundaries are determined by meaningful transitions in physical interactions rather than fixed temporal intervals. Importantly, visually similar motions or stationary states may correspond to different atomic actions depending on the object interaction and the functional role of the arm.

\begin{description}[font=\normalfont\ttfamily, itemsep=0.25em]

\item[reach] An empty gripper approaches a target object in preparation for grasping or physical contact. When followed by a grasp, the segment ends when the gripper begins to close.

\item[grasp] The gripper closes around an object to establish a secure grasp. The segment ends when the object is securely held between and in contact with both gripper fingers.

\item[move] The arm transports or maintains a grasped object. This includes temporarily holding the object stationary, stabilizing it for interaction by the other arm, and waiting for an object handover. Functional interactions involving held objects, such as pouring or wiping, are assigned their corresponding action types.

\item[release] The gripper opens to relinquish its grasp on a previously held object.

\item[handover] The transferring arm brings a held object toward the receiving end effector and releases it as part of the transfer.

\item[rotate] The arm changes the orientation of an object by rotating it about an axis.

\item[flip] The arm turns an object over or reverses its overall orientation.

\item[insert] The arm guides an object into a designated hole, slot, or receptacle.

\item[push] The end effector or a held object applies contact force to a target, causing it to move in the pushing direction.

\item[pull] The arm displaces a target object through a pulling interaction.

\item[open] The arm opens an articulated structure, such as a door, drawer, or lid. The segment covers the opening interaction, while any preceding handle grasp and subsequent release are annotated separately when present.

\item[close] The arm closes an articulated structure, such as a door, drawer, or lid. As with \texttt{open}, any preceding handle grasp and subsequent release are annotated separately when present.

\item[press] The end effector or a held object applies pressure to a target surface.

\item[click] The arm actuates a discrete control, such as a push button, through a clicking interaction.

\item[toggle] The arm operates a switch to change its state.

\item[strike] The arm delivers an impact to a target using the end effector or a held tool.

\item[pour] The arm tilts a held container to transfer its contents into another container or onto a target surface. The complete interaction, including tilting, dispensing, and returning the container to an upright orientation, constitutes a single atomic action.

\item[wipe] The arm manipulates a cloth, sponge, brush, or similar tool to wipe, brush, or sweep an object or surface. A continuous wiping interaction is treated as a single segment.

\item[return] The arm moves back to a predefined resting configuration, such as its initial pose at the beginning of the demonstration.

\item[idle] The arm is not actively involved in manipulation, holds no object, and maintains no physical contact with the target. It may remain stationary or move away without engaging in a meaningful interaction. In contrast, maintaining a grasped object is classified as \texttt{move}, while returning to a designated resting configuration is classified as \texttt{return}.

\item[other] A task-relevant action that cannot be adequately described by any of the predefined action types, such as empty-gripper actuation, stirring, or folding. Its specific interaction semantics are recorded in the \texttt{action\_keywords} field.

\end{description}
\section{Data Annotation}
\label{app:annotation}

Accurate and consistent semantic annotations are essential for effective post-training. However, employing frontier VLMs, such as GPT and Claude, to annotate every demonstration incurs substantial financial costs. Directly employing more economical VLMs, on the other hand, often leads to incorrect atomic action classifications, inaccurate temporal boundaries, and inconsistent descriptions across demonstrations of the same task, compromising the quality of the resulting supervision.

\begin{figure}[!t]
  \centering
  \includegraphics[width=\linewidth]{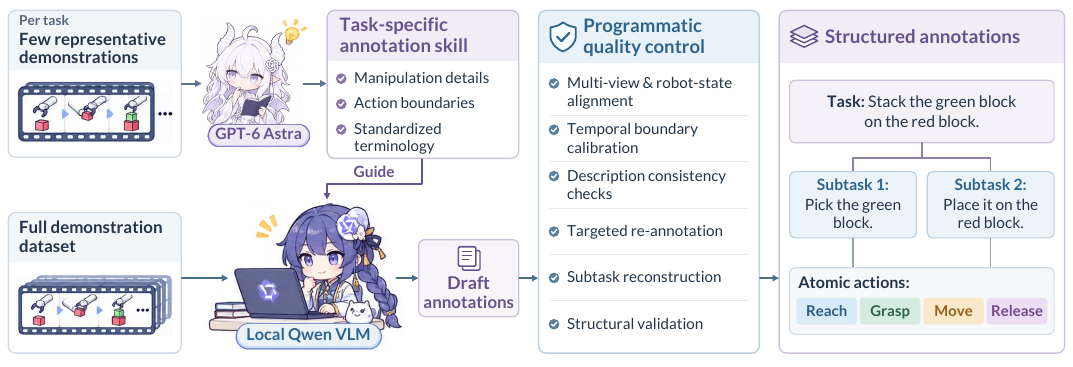}
  \caption{\textbf{Skill-guided data annotation.} GPT-6 Astra generates a reusable task-specific annotation skill from a few representative demonstrations, guiding a local Qwen VLM to annotate the full dataset. Programmatic quality control further refines the draft annotations into structured subtask-level and atomic-level supervision.}
  \label{fig:annotation_pipeline}
\end{figure}

To address this issue, we adopt a skill-guided annotation pipeline (\cref{fig:annotation_pipeline}) that leverages the capabilities of a frontier model to guide scalable annotation with a locally deployable VLM, Qwen3.8-Flash-Next in our implementation. For each task, we first provide GPT-6 Astra with a small set of representative demonstrations and instruct it to generate a reusable task-specific annotation skill. Each skill specifies critical manipulation details, semantic boundary criteria, and standardized terminology for describing atomic actions. These skills are subsequently incorporated into the annotation prompts of the local VLM, guiding it to produce consistent atomic-level and subtask-level annotations across demonstrations.
To further improve annotation quality, our pipeline incorporates a set of procedures including multi-view and robot-state alignment, state-grounded temporal boundary calibration, cross-trajectory description consistency checks, and automated structural validation. Together, these mechanisms enhance annotation accuracy and semantic consistency while substantially reducing reliance on costly frontier models.

\section{VLM Planning and Instruction Grounding}
\label{sec:vlm_planning}

We employ Qwen as our high-level VLM planner, which generates an ordered sequence of grounded atomic instructions for each subtask based on the overall task goal, latest observation, and execution history.

\paragraph{Atomic instruction format.}
For bimanual manipulation, we specify a separate instruction sequence for each arm. An arm not participating in the current subtask receives an \texttt{[idle]} instruction to remain still. For each participating arm, we append the same instruction after its final manipulation action, aligning the language condition with the state-preserving continuous EOS. The final non-idle manipulation action provides the semantic context for EOS detection. The following example illustrates a VLM-generated instruction sequence for the bowl-stacking task, including grounded details of the grasping configuration and placement strategy.

\begin{quote}
    \small
    \noindent\textbf{Left arm:}\\
    \texttt{[idle]} Remain still.

    \medskip
    \noindent\textbf{Right arm:}\\
    First: \texttt{[reach]} The right arm moves its open gripper toward the near rim of the light blue bowl with darkened rim on the right, positioning one finger inside and one outside the rim.

    Then: \texttt{[grasp]} The right gripper closes around the rim of the light blue bowl with darkened rim and holds it.

    Then: \texttt{[move]} The right arm carries the light blue bowl with darkened rim over the smooth bowl with glossy finish and lowers it onto the smooth bowl with glossy finish.

    Then: \texttt{[release]} The right gripper opens and leaves the light blue bowl with darkened rim nested on top of the smooth bowl with glossy finish.

    Then: \texttt{[idle]} Remain still.
\end{quote}

\paragraph{Instruction-based semantic memory.}
Long-horizon manipulation often requires reasoning about past interactions that cannot be fully inferred from the current observation, as exemplified by the memory-dependent tasks in RMBench. Rather than requiring the WAM to maintain a long history of visual observations and robot actions, Democritus maintains execution history in the semantic space of the VLM.

An additional advantage of our atomic instruction interface is that the instruction sequences generated by the VLM naturally provide structured descriptions of the intended physical interactions, including the manipulated objects, acting arms, action order, and spatial constraints. By retaining these sequences together with their verified execution outcomes, the VLM constructs a compact semantic memory of past interactions without requiring a separate memory module. This memory allows the VLM to reason about which objects have been manipulated, which subtasks have been completed, and which strategies have previously failed, even when such information is no longer directly observable.

Importantly, the instruction sequences serve a dual purpose: they guide future physical execution and, together with execution feedback, represent past interactions. This allows the VLM to leverage its language-based reasoning capabilities for history-dependent planning and reflective failure recovery, while the WAM remains focused on observation-conditioned physical execution. Such a division of responsibilities helps explain the substantial improvements of Democritus on memory-dependent manipulation tasks in RMBench.

\begin{figure}[!htbp]
  \centering
  \includegraphics[width=\linewidth]{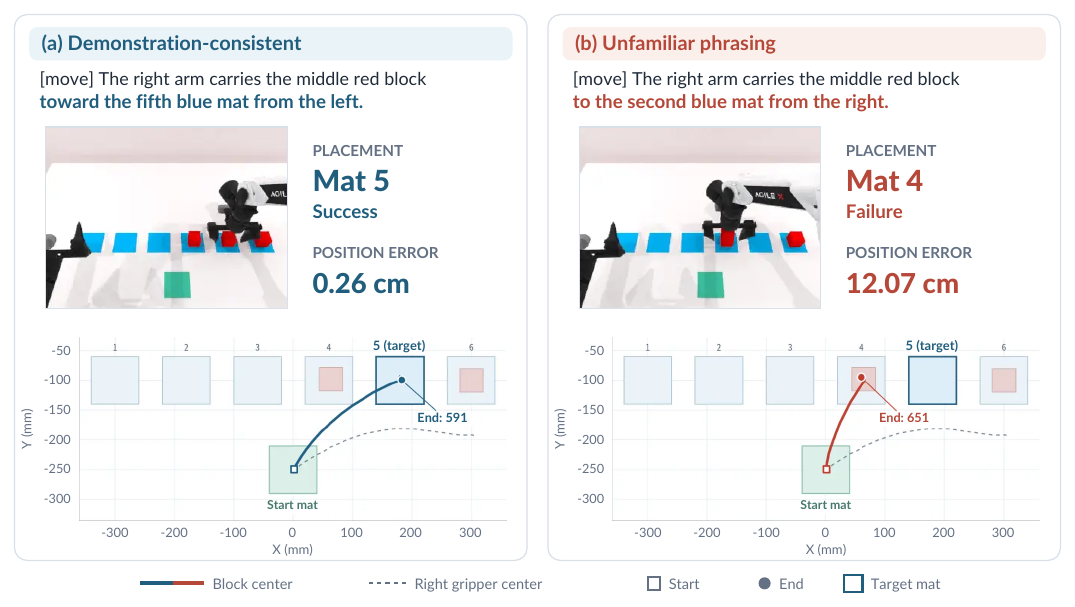}
  \caption{\textbf{Sensitivity to instruction phrasing on RMBench.} Two instructions referring to the same target mat yield different placement outcomes under the same initial state, model checkpoint, and random seed. The demonstration-consistent phrasing achieves a position error of 0.26~cm, whereas the unfamiliar phrasing leads to placement on the adjacent mat with an error of 12.07~cm.}
  \label{fig:language_sensitivity}
\end{figure}

\paragraph{Sensitivity to instruction phrasing.}
A limitation of our current framework is its sensitivity to linguistic variations. Although semantic post-training improves fine-grained instruction following, the relatively limited scale of task-specific supervision restricts generalization to unfamiliar linguistic expressions. For instance, in the \texttt{place\_block\_mat} task of RMBench, referring to the target as ``the fifth blue mat from the left'' results in successful placement, whereas referring to the same target as ``the second blue mat from the right'' leads to incorrect placement (\cref{fig:language_sensitivity}). Although both expressions specify the same physical destination, only the former follows the left-to-right counting convention used in our post-training demonstrations. This example highlights the remaining gap between behavioral and linguistic generalization.

\paragraph{In-context instruction grounding.}
To mitigate this limitation, we incorporate the atomic action vocabulary and annotated instruction sequences from four representative demonstrations into the VLM prompt. These in-context examples encourage the VLM to generate instructions consistent with the linguistic conventions used during WAM post-training, without prescribing a particular task solution. The VLM retains the freedom to decompose tasks, compose atomic actions, specify execution details, and revise its strategies based on observations and execution history. In this way, we standardize the language interface between the VLM and WAM while preserving the planning flexibility of the VLM. Improving the linguistic diversity and coverage of semantic post-training supervision may further alleviate this sensitivity.

\Needspace{0.8\textheight}
\section{Fine-Grained Control within Atomic Actions}
\label{app:instruction-following}

Atomic actions provide an appropriate semantic abstraction for robotic manipulation, allowing high-level planners to specify intended physical interactions without prescribing every execution detail. In most cases, given an atomic instruction and the current observation, a WAM can leverage its embodied priors to autonomously determine how to execute the action. However, certain tasks require additional constraints on execution details, such as a specific grasping location, placement position, or object orientation. In such cases, the grounded description of an atomic action provides a flexible interface for specifying these task-critical constraints while leaving the remaining execution details to the WAM.

\begin{figure}[!htbp]
  \centering
  \includegraphics[width=0.85\linewidth]{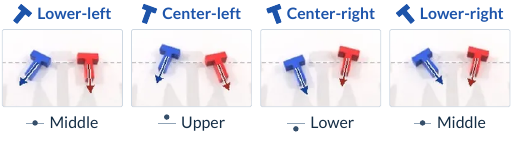}
  \caption{\textbf{Orientation and position labels for SwapT in RMBench.} The top label describes the blue block's orientation (blue arrow), and the bottom label gives its position relative to the dashed line. In the first and last panels, the blue block points \emph{Lower-left} and \emph{Lower-right}, respectively, while both positions are labeled \emph{Middle}.}
  \label{fig:swapt_pose}
\end{figure}

In many existing manipulation benchmarks, target positions are indicated by explicit visual cues, such as placement mats, and target orientations are largely predetermined. Detailed spatial instructions are therefore often unnecessary. A more challenging example is the \texttt{SwapT} task in RMBench (\cref{fig:swapt_pose}), which requires exchanging both the positions and orientations of two T-shaped blocks. OpenWAM succeeds in only one out of 20 evaluation trials (5\%). To provide more precise control over atomic action execution, we discretize object orientations into four categories (lower-left, center-left, center-right, and lower-right) and positions into three categories (lower, middle, and upper), incorporating these spatial constraints into the corresponding atomic instructions during semantic post-training.

With 50 post-training demonstrations, Democritus achieves a success rate of 50\% (10/20). After incorporating 100 additional demonstrations into post-training, the success rate further increases to 65\% (13/20). For fair comparison with OpenWAM, our main benchmark results use only the original 50 demonstrations.

These results suggest that semantic post-training can extend the controllability of atomic actions to increasingly detailed execution constraints. Importantly, such detailed supervision does not require further decomposing atomic actions into smaller behavioral units. Instead, the atomic action vocabulary provides a stable semantic structure, while grounded language descriptions offer variable levels of specificity according to task requirements. Although the current performance remains limited, improving the precision and generalizability of such language-conditioned execution through semantic post-training represents a promising direction for future research.

\end{document}